\documentclass[10pt,twocolumn,letterpaper]{article}

\usepackage[pagenumbers]{cvpr} 

\usepackage{xcolor}
\usepackage{booktabs}
\definecolor{lightred}{RGB}{255,210,210}
\definecolor{lightorange}{RGB}{255,230,180}
\definecolor{lightyellow}{RGB}{255,248,180}
\usepackage{pifont}
\definecolor{cvprblue}{rgb}{0.21,0.49,0.74}
\usepackage[pagebackref,breaklinks,colorlinks,allcolors=cvprblue]{hyperref}

\def\confName{CVPR}
\def\confYear{2027}

\title{4Sight: Feed-Forward 4D Reconstruction in the Dark}

\author{
Ruirui Lin \quad Joanne Lin \quad David Bull \quad Nantheera Anantrasirichai\\
{\small Visual Information Laboratory, University of Bristol, United Kingdom}
}

\makeatletter
\g@addto@macro\@maketitle{
    \begin{center}
        \centering
        \vspace{-4mm}
        \includegraphics[width=\linewidth]{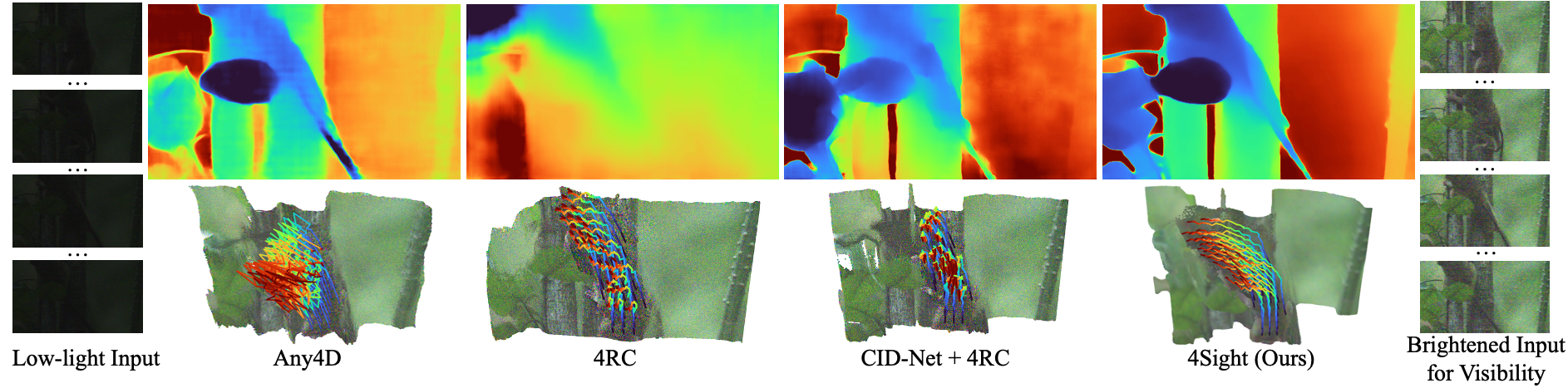}
        \captionsetup{hypcap=false}
        \captionof{figure}{\textbf{Feed-forward 4D reconstruction on unseen, professionally filmed footage captured under moonlight.} A tarsier jumps out of view through the top-left corner. Top: video depth; bottom: reconstructed 3D geometry and tracking. 4RC produces incorrect depth estimates, Any4D produces scattered motion trajectories, and the two-stage pipeline CID-Net\,+\,4RC also fails to track the animal despite enhancement. In contrast, \textbf{4Sight} produces cleaner geometry, suppresses noise, preserves the relative depth ordering of the tarsier, leaves and tree trunk, and tracks the animal's motion with only 9.6M trainable parameters (0.63\% of 4RC).}
        \label{fig:teaser}
        \vspace{-1mm}
    \end{center}
}
\makeatother

\begin{document}
\maketitle
\begin{abstract}
Feed-forward 4D reconstruction remains vulnerable to low light, particularly in 3D tracking. Although enhancement can improve visibility and depth estimation, it does not consistently restore accurate camera poses or 3D trajectories.
We therefore introduce \textbf{4Sight}, a parameter-efficient framework that adapts a pretrained 4D reconstruction model (4RC) to low-light videos while keeping its backbone and prediction heads frozen. With only 9.6M trainable parameters, 4Sight combines a Degradation-Conditioned Encoder (DCE), integrating low-rank updates with degradation-conditioned feature modulation, and Feature Refinement (FR) that refines the features read by the prediction heads. We further propose Clean-Twin Distillation, which transfers feature relations, camera geometry, and 3D motion from a frozen clean-video teacher, alongside ground-truth depth supervision. 
Across ten benchmarks, 4Sight reduces 4RC's tracking error by 28--45\% and pose error by 29\%. On real low-light data, it reduces pose error by 39\%, while a two-stage enhancement-and-reconstruction pipeline worsens it.  Code will be released upon acceptance.
\end{abstract}

\section{Introduction}
\label{sec:intro}

Recovering scene geometry and motion from video is
a fundamental problem in computer vision, supporting
applications in robotics, autonomous navigation, immersive technologies,
and dynamic scene understanding. Recent feed-forward
models have substantially advanced the joint estimation of
3D structure and camera poses directly from
images~\cite{wang2025vggt,wang2025pi}.
Building on these advances, methods such as
Any4D~\cite{karhade2025any4d} and
4RC~\cite{luo20264rc} extend reconstruction to
dynamic scenes by jointly estimating geometry and
3D motion to recover point trajectories over
time. Reliable 4D reconstruction under low-light conditions is particularly relevant to nighttime autonomous navigation and robotic operation in dim environments, where systems must estimate spatial structure and track moving objects despite limited visibility. However, existing models are primarily developed
and evaluated on well-exposed videos, leaving their
robustness to low-light conditions 
largely unexplored.

Low-light video presents challenges beyond
reduced brightness. Limited photon counts lead
to poor signal-to-noise ratios, while sensor
noise and image processing further obscure
fine details, weaken local contrast, and
distort color information. Motion blur and
spatially structured noise can further
complicate the recovery of reliable geometric
features and temporal correspondences.
These degradations affect video depth, camera pose,
and 3D tracking, with particularly severe
performance losses in tracking (see~\cref{fig:severity}).
Although low-light enhancement can improve
image visibility and recover some geometric
information, it does not consistently restore
accurate camera estimates or 3D trajectories, as shown in~\cref{fig:teaser}.
This suggests that improving visual quality
alone is insufficient for robust 4D
reconstruction.

Recent work has begun to address 3D
reconstruction under low-light conditions.
Dark3R~\cite{guo2026dark3r} adapts pretrained
geometric representations to noisy raw images
for structure from motion, while
DarkVGGT~\cite{Kweon2026DarkVGGTST}
incorporates thermal observations for
feed-forward depth and camera estimation.
Low-light neural rendering methods, such as
Luminance-GS~\cite{cui_luminance_gs}
and L$^2$DGS~\cite{Kumar_2026_l2dgs},
focus on novel-view synthesis, with the latter
extending to dynamic scenes. These approaches
advance low-light reconstruction but do not
directly address the joint feed-forward recovery
of video depth, camera pose, and 3D point
trajectories from RGB video alone. These complementary outputs support a coherent understanding of dynamic scenes, where depth captures spatial structure, camera pose accounts for viewpoint changes, and 3D trajectories describe scene-point motion over time.  Recovering them in a feed-forward model avoids per-scene optimization, supporting applications that require rapid perception from standard RGB cameras. However, joint recovery is particularly challenging in low light, where noise and poor visibility obscure both geometric cues and temporal correspondences.

To address this problem, we introduce \textbf{4Sight}, a feed-forward framework for 4D reconstruction from low-light RGB videos. Building on pretrained 4RC~\cite{luo20264rc}, we develop two complementary adaptation modules with only 9.6M trainable parameters (0.63\% of 4RC). The Degradation-Conditioned Encoder (DCE) combines low-rank attention updates with frame-wise degradation conditioning to adapt intermediate representations to estimated degradation characteristics. The Feature Refinement (FR) modules combine degradation profiles with patch features to produce content-dependent, spatially varying modulation across multiple encoder levels. This allows adaptation both within the encoder and at the feature levels used for geometry and motion prediction, while keeping the pretrained backbone and prediction-head weights frozen.

We further introduce Clean-Twin
Distillation to guide low-light adaptation
using a frozen clean-video teacher.
Instead of directly matching individual
features, we distill pairwise patch
relationships between clean and degraded
representations. Camera and 3D motion
distillation, together with ground-truth
depth supervision, provide complementary
training signals for the reconstruction
tasks. We evaluate 4Sight across benchmarks
covering video depth, camera pose, and dense
and sparse 3D tracking under synthetic
low-light degradations, alongside real
low-light camera-pose evaluation.
Our results demonstrate improvements over frozen 4RC across all evaluated task categories, with consistent gains over LoRA-adapted 4RC in dense 3D tracking and camera-pose estimation.
We also reveal how reconstruction performance
changes with degradation severity.

Our contributions are summarized as follows:
\begin{itemize}
    \item To the best of our knowledge, 4Sight is the \textbf{first} feed-forward low-light 4D reconstruction method that jointly recovers video depth, camera pose, and 3D point trajectories from low-light RGB video.
    
    \item We design a parameter-efficient adaptation framework that combines a Degradation-Conditioned Encoder (DCE) with Feature Refinement (FR). DCE integrates low-rank attention updates with frame-wise degradation conditioning, while FR enables spatially varying, content-dependent refinement of features.

    \item We introduce Clean-Twin Distillation, which transfers relational feature information, camera geometry, and 3D motion from a pretrained clean-video teacher to guide low-light adaptation.
\end{itemize}
\begin{figure*}[t]
    \centering
    \vspace{-1mm}
    \includegraphics[width=\textwidth]{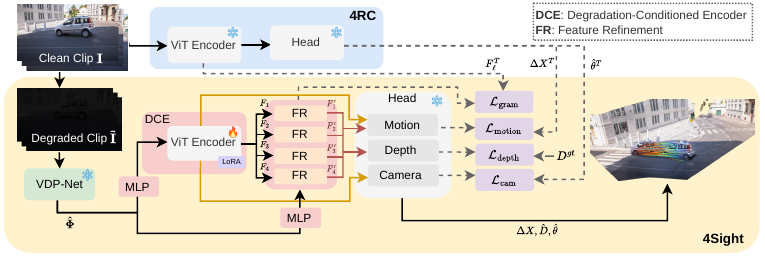}
    \caption{
    \textbf{Overview of 4Sight}. A frozen VDP-Net estimates degradation parameters from the low-light input to condition the Degradation-Conditioned Encoder (DCE) and Feature Refinement (FR) modules. DCE incorporates LoRA and degradation-conditioned modulation into the pretrained encoder, while four independently parameterized FR modules refine the exported patch features before reconstruction. During training, a frozen 4RC teacher provides clean-reference supervision through feature-relation, motion, and camera distillation, alongside ground-truth depth supervision. 
    }
    \label{fig:4sight_overview}
    \vspace{-2mm}
\end{figure*}

\section{Related work}
\label{sec:relatedwork}

\noindent \textbf{3D and 4D reconstruction}
Learning-based reconstruction methods increasingly replace components of traditional, computationally-expensive pipelines such as SfM~\cite{Schonberger_2016_CVPR} with direct geometric prediction. DUSt3R~\cite{dust3r_cvpr24} predicts pairwise pointmaps, while VGGT~\cite{wang2025vggt} supports multi-view reconstruction. MonST3R~\cite{zhang2024monst3r}, $\pi^3$~\cite{wang2025pi}, DA3~\cite{depthanything3} and CUT3R~\cite{cut3r} further reconstruct geometry from dynamic scenes. However, per-frame geometry alone does not establish temporal correspondences. Complementary tracking methods follow points over time, either in image space~\cite{Karaev_2025_ICCV} or in 3D using depth priors~\cite{SpatialTracker}, geometric features~\cite{tapip3d} or jointly learned geometry~\cite{SpatialTrackerV2}. However, they follow sparse points and mostly rely on separate depth estimates or iterative refinement.

Feed-forward 4D reconstruction methods instead combine geometry and motion estimation. St4RTrack~\cite{st4rtrack2025} uses pairwise pointmap prediction for reconstruction and tracking, while MoVieS~\cite{movies} utilizes Gaussian primitives for dynamic view synthesis and tracking. Any4D~\cite{karhade2025any4d} and V-DPM~\cite{sucar2026vdpm} predict geometry and scene motion, while Trace Anything~\cite{liu2025traceanything}
represents 3D motion as continuous trajectory fields. D4RT~\cite{zhang2026d4rt} and 4RC~\cite{luo20264rc} support querying point positions or motion across time. Point4D~\cite{jeon2026point4d} extends reconstruction to long videos through trajectory chaining with 3D queries. However, these methods are trained and evaluated almost exclusively on well-exposed videos. Building on these advances, we investigate low-light robustness and parameter-efficient adaptation of a pretrained 4D reconstruction model, focusing on both geometry and tracking.

\vspace{1mm}
\noindent \textbf{Low-light enhancement and reconstruction.} 
Low-light enhancement methods restore visibility with learned models ranging from CNNs and Transformers to diffusion and state-space architectures~\cite{lv2018mbllen,Cai_2023_ICCV,jiang2023low,Yan_HVICID,Zero-DCE++}, and video methods utilize temporal alignment or recurrent design to reduce flickering~\cite{wang2021sdsd,He2026waveLUT,huang2025bvimamba,lin2026dwta}. They restore image quality, but do not consistently translate into better geometry or tracking. Reconstruction in low light has mostly relied on per-scene optimization: NeRF and Gaussian-splatting methods reconstruct static scenes from raw~\cite{rawnerf,jin2024le3d} or sRGB~\cite{cui_aleth_nerf,cui_luminance_gs} images with known camera poses, and L$^2$DGS~\cite{Kumar_2026_l2dgs} further extends this to dynamic scenes, targeting view synthesis rather than feed-forward geometry or tracking predictions. More recently, feed-forward models have been adapted to low light. Dark3R~\cite{guo2026dark3r} adapts MASt3R~\cite{mast3r_eccv24} to noisy raw images by distilling features from clean-image inputs, and shows that frame-wise denoising breaks multi-view consistency. DarkVGGT~\cite{Kweon2026DarkVGGTST} adapts a frozen VGGT~\cite{wang2025vggt} with LoRA and a paired thermal stream to estimate depth and pose. 
Despite these advances, jointly recovering geometry, camera motion, and 3D point trajectories from low-light video remains challenging. Noise and reduced visibility complicate temporal correspondence, particularly in the presence of scene motion and occlusion. We address this problem by adapting a pretrained feed-forward 4D reconstruction model to recover depth, camera pose, and 3D point trajectories from RGB video alone.

\section{Methodology}

Given a batch of low-light videos $\tilde{\mathbf I}\in\mathbb R^{B\times T\times3\times H\times W}$, where $B$ denotes the batch size, $T$ the sequence length, and $H\times W$ the spatial resolution, we aim to jointly recover video depth, camera parameters, and 3D point trajectories. We build upon 4RC~\cite{luo20264rc}, a feed-forward model for joint geometry and motion reconstruction. However, its performance degrades significantly under low-light conditions, where noise and reduced visibility compromise geometric and motion estimation, as shown in \cref{fig:teaser}. 

 As illustrated in~\cref{fig:4sight_overview}, the proposed 4Sight is a parameter-efficient adaptation framework comprising a Degradation-Conditioned Encoder (DCE) and Feature Refinement (FR). DCE combines LoRA-based attention adaptation with frame-wise degradation conditioning, while FR fuses clip-level degradation descriptors with local patch features to generate spatially varying, content-dependent modulation maps. 
 We train only the inserted adaptation modules, totaling 9.63M trainable parameters while keeping the pretrained backbone and prediction heads frozen.
 
During training, we construct paired clean and degraded videos $(\mathbf I,\tilde{\mathbf I})$ using the degradation synthesis pipeline of ELVIS~\cite{Lin2026ELVIS}, with parameters sampled from a statistical bank estimated from a set of real low-light videos. Since the type and severity of low-light degradations vary across videos and frames, we explicitly condition the adaptation modules on an estimated degradation profile, enabling feature modulation to adapt to the input conditions. We employ a pretrained, unsupervised frozen VDP-Net~\cite{Lin2026ELVIS} to estimate a degradation profile $\hat{\boldsymbol\Phi}$ from the degraded video:
\begin{equation}
\hat{\boldsymbol\Phi}
=\mathcal E_{\mathrm{VDP}}(\tilde{\mathbf I})
\in[0,1]^{B\times T\times9}.
\end{equation}
The first six dimensions, denoted $\hat\phi_c$, characterize clip-level degradation properties: exposure, shot noise, read noise, quantization, banding magnitude, and banding angle. The remaining three, $\hat\phi_b$, describe frame-dependent blur through two scale parameters and an orientation angle, so that $\hat{\boldsymbol\Phi}=[\hat\phi_c,\hat\phi_b]$. DCE is conditioned on all degradation parameters to adapt encoder features to both clip-level degradations and frame-specific blur. Since FR operates on these already conditioned features, we condition it only on $\hat\phi_c$, which gives it a degradation context that is consistent across frames. Frame-specific blur can still influence refinement through the DCE features, which FR combines with $\hat\phi_c$ to generate content-dependent spatial modulation. This is further supported in \cref{tab:ablation_components}.

\subsection{Degradation-Conditioned Encoder (DCE)}
The DCE combines low-rank adaptation (LoRA)~\cite{hu2022lora} with degradation-conditioned modulation. While LoRA provides weight updates shared across inputs, the modulator enables feature adaptation to the degradation profile of each frame. LoRA is applied to the query-key-value and output projections of each attention block, while a shared conditioning MLP mapper combines the nine estimated degradation descriptors with learned block embeddings to generate scale, shift, and gate vectors for the attention and feed-forward branches. These parameters are broadcast across tokens within each frame, including camera and time tokens.
Following the affine modulation mechanism in PixIE~\cite{lin2026pixie}, we define the modulation as
\begin{equation}
\mathrm{Mod}(\mathbf z;\mathbf s,\mathbf b)
=(1+\mathbf s)\odot\mathbf z+\mathbf b,
\label{eq:modulation}
\end{equation}
where $\mathbf z$ denotes the features being modulated, and $\mathbf s$ and $\mathbf b$ are the predicted scale offsets and shifts. Let $\mathbf h$ denote the input tokens to the transformer block and $\mathbf u$ the intermediate features after attention. With $\mathbf g$ denoting the predicted residual gates, the adapted block is formulated as
\begin{equation}
\begin{aligned}
\mathbf u={}&\mathbf h+(1+\mathbf g^a)\odot
\mathrm{LS}_1\Big[
\\[-2pt]
&\quad\mathrm{Attn}_{\mathrm{LoRA}}\big(
\mathrm{Mod}(\mathrm{LN}_1(\mathbf h);
\mathbf s^a,\mathbf b^a)\big)\Big],\\[3pt]
\mathbf h_{\mathrm{out}}={}&
\mathbf u+(1+\mathbf g^f)\odot
\mathrm{LS}_2\Big[
\\[-2pt]
&\quad\mathrm{FFN}\big(
\mathrm{Mod}(\mathrm{LN}_2(\mathbf u);
\mathbf s^f,\mathbf b^f)\big)\Big].
\end{aligned}
\end{equation}
Here, $a$ and $f$ denote the attention and feed-forward branches, respectively. $\mathrm{LN}$ and $\mathrm{LS}$ are the original frozen LayerNorm and LayerScale operations. We adopt identity-centered modulation with zero-initialized conditioning outputs and LoRA updates, preserving the pretrained computation at initialization.

Following 4RC~\cite{luo20264rc}, we adopt the ViT encoder with alternating frame-wise and global attention, incorporating camera and time tokens for geometry and motion decoding. 
As in 4RC, we extract four levels of patch features $\{\mathbf F_\ell\}_{\ell\in\Lambda}$ from encoder blocks $\{19,27,33,39\}$, where $\Lambda=\{1,2,3,4\}$ indexes the exported feature levels. These features are further refined, while camera and time tokens bypass the separate feature adapters.


\subsection{Feature Refinement (FR)}
We refine the four exported feature levels using independent modulation-based adapters, each combining degradation-conditioned modulation with gated residual processing and channel attention. All adapters operate on the same patch-grid resolution, with their outputs fed to the pretrained prediction heads.

At each level $\ell$, the exported features $\mathbf F_\ell$ are projected into a compact representation $\mathbf x_\ell$. The six clip-level degradation descriptors are broadcast over the patch grid and fused with $\mathbf x_\ell$ to obtain a conditioning feature $\mathbf q_\ell$. A convolutional mapper generates spatially varying scale, shift, and gate maps for the two residual branches.
Using the modulation operator in~\cref{eq:modulation}, the refinement is given by
\begin{equation}
\begin{aligned}
\mathbf y_\ell={}&\mathbf x_\ell+
\mathbf g^a_\ell\odot\mathrm{Attn}_\ell\Big[
\mathrm{Mod}\big(
\mathrm{RN}_1(\mathbf x_\ell);
\mathbf s^a_\ell,\mathbf b^a_\ell\big)\Big],\\[3pt]
\mathbf x'_\ell={}&\mathbf y_\ell+
\mathbf g^f_\ell\odot\mathrm{FFN}_\ell\Big[
\mathrm{Mod}\big(
\mathrm{RN}_2(\mathbf y_\ell);
\mathbf s^f_\ell,\mathbf b^f_\ell\big)\Big],
\end{aligned}
\end{equation}
where $\mathrm{RN}$ denotes RMSNorm, $\mathrm{Attn}$ used here employs transposed channel attention for efficient feature refinement. Unlike the frame-wise conditioning in DCE, FR generates spatially varying modulation maps over the patch grid, enabling location-dependent feature refinement. The refined features are obtained through a projected residual correction:
\begin{equation}
\mathbf F'_\ell=\mathbf F_\ell+
\mathrm{Restore}\left(
\mathcal P_{\mathrm{out},\ell}
(\mathbf x'_\ell-\mathbf x_\ell)
\right),
\end{equation}
where $\mathcal P_{\mathrm{out},\ell}$ projects the correction back to the original channel dimension.

We retain the pretrained geometry, camera, and motion heads of 4RC and freeze their weights to preserve their learned mappings from features to geometry and motion. The geometry head predicts depth $\hat D$ and rays from the four refined feature levels, while the camera head estimates camera parameters $\hat{\boldsymbol\theta}$ from the final camera token. The motion decoder combines the refined features and time tokens to predict 3D displacement $\Delta\mathbf X$ for a selected query frame and target time. Adding these displacements to the query-frame 3D positions yields point trajectories.

\vspace{2mm}\noindent\textbf{Complementary roles of DCE and FR.}
The two modules differ in where they act and in the granularity of their modulation. DCE acts inside every encoder block, before the global-attention layers that relate frames, and applies one set of modulation vectors per frame, shared by all tokens including the camera and time tokens. It adapts the encoder to degradation that is uniform within a frame, such as exposure, noise level and frame-specific blur. FR acts on the four feature levels read by the heads and predicts a separate modulation at each patch location from the features and the
clip-level profile \(\hat\phi_c\). This is motivated by the characteristics of low-light noise within a frame, such that shot noise grows with the signal, so dark regions have a lower signal-to-noise ratio (SNR) than bright ones, and banding is spatially structured.

\subsection{Clean-Twin Distillation}
We train 4Sight using paired clean and degraded videos in a teacher--student framework, where $\mathrm T$ and $\mathrm S$ denote teacher and student predictions, respectively. The frozen pretrained 4RC teacher processes the clean video as shown  in~\cref{fig:4sight_overview}, while the adapted student receives its degraded counterpart. Clean-Twin Distillation combines feature-relation, 3D motion, and camera supervision from the teacher, alongside ground-truth depth supervision. The overall objective is
\begin{equation}
\mathcal L=\mathcal L_{\mathrm{depth}}
+\lambda_{g}\mathcal L_{\mathrm{gram}}
+\lambda_{m}\mathcal L_{\mathrm{motion}}
+\lambda_{c}\mathcal L_{\mathrm{cam}},
\label{eq:total_loss}
\end{equation}
where $\lambda_{g}$, $\lambda_{m}$ and $\lambda_{c}$ weight the feature-relation, motion and camera distillation terms.

\vspace{2mm}
\noindent\textbf{Depth supervision.}
Following the scale-invariant depth formulation~\cite{eigen2014depth}, we supervise
predicted depth using an $\ell_1$ loss on centered log-depth residuals:
\begin{equation}
\mathcal L_{\mathrm{depth}}=
\frac{1}{|\mathcal V|}
\sum_{i\in\mathcal V}|r_i-\bar r|,
\;\;
r_i=\log\hat D_i-\log D_i^{\mathrm{gt}},
\label{eq:depth_loss}
\end{equation}
where $\mathcal V$ contains all valid pixels across the clip and $\bar r$ is their mean residual. Centering over the entire clip removes a single global scale offset shared by all frames.

\begin{table*}[t]
\centering
\caption{Evaluation of 4D reconstruction through dense and sparse 3D point tracking under synthetic low-light degradation. Red, orange, and yellow highlight the best, second-best, and third-best results in each column, respectively. ``--'' indicates not available.}
\label{tab:tracking}
\footnotesize
\setlength{\tabcolsep}{4pt}
\setlength{\fboxsep}{2pt}
\begin{tabular}{l cc cc cc cc cc}
\toprule
& \multicolumn{4}{c}{Dense Tracking} & \multicolumn{6}{c}{Sparse Tracking} \\
\cmidrule(lr){2-5}\cmidrule(lr){6-11}
& \multicolumn{2}{c}{Kubric} & \multicolumn{2}{c}{Waymo} & \multicolumn{2}{c}{PO} & \multicolumn{2}{c}{ADT} & \multicolumn{2}{c}{PStudio} \\
\cmidrule(lr){2-3}\cmidrule(lr){4-5}\cmidrule(lr){6-7}\cmidrule(lr){8-9}\cmidrule(lr){10-11}
Method & APD$\uparrow$ & EPE$\downarrow$ & APD$\uparrow$ & EPE$\downarrow$ & APD$\uparrow$ & EPE$\downarrow$ & APD$\uparrow$ & EPE$\downarrow$ & APD$\uparrow$ & EPE$\downarrow$ \\
\midrule
SpatialTrackerV2~\cite{SpatialTrackerV2} & -- & -- & -- & -- & 61.27 & 0.6831 & 82.44 & 0.3102 & 70.72 & 0.3247 \\
St4RTrack~\cite{st4rtrack2025} & -- & -- & -- & -- & 47.57 & 0.8120 & 66.59 & 0.4823 & 63.39 & 0.4197 \\
V-DPM~\cite{sucar2026vdpm} & 56.33 & 3.3816 & 38.70 & \colorbox{lightyellow}{2.6646} & 75.62 & \colorbox{lightred}{0.3025} & \colorbox{lightyellow}{84.10} & \colorbox{lightyellow}{0.2116} & \colorbox{lightred}{87.02} & \colorbox{lightred}{0.1310} \\
Trace Anything~\cite{liu2025traceanything} & 42.78 & 3.6875 & 17.23 & 7.8319 & 43.12 & 1.1390 & 70.93 & 0.4312 & 58.87 & 0.4522 \\
Any4D~\cite{karhade2025any4d} & 38.39 & 3.6533 & 14.07 & 7.2866 & 53.08 & 0.8350 & 69.68 & 0.4222 & 69.59 & 0.3116 \\
\midrule
Zero-DCE++~\cite{Zero-DCE++} $+$ 4RC & 59.99 & 2.4910 & 43.26 & 3.5080 & 60.25 & 0.7007 & 80.94 & 0.2990 & 73.27 & 0.2972 \\
CID-Net~\cite{Yan_HVICID} $+$ 4RC & \colorbox{lightyellow}{63.01} & \colorbox{lightyellow}{1.9403} & 43.03 & 3.6867 & \colorbox{lightyellow}{75.77} & 0.4174 & 83.26 & 0.2330 & 76.72 & 0.2645 \\
SDSD-Net~\cite{wang2021sdsd} $+$ 4RC & 59.42 & 2.3732 & 43.32 & 3.2217 & 65.31 & 0.5916 & 80.52 & 0.3048 & 81.86 & 0.1987 \\
\midrule
4RC~\cite{luo20264rc} & 62.00 & 2.0525 & \colorbox{lightyellow}{44.66} & 2.9897 & 67.84 & 0.6056 & 83.72 & 0.2495 & 78.04 & 0.2359 \\
4RC (LoRA) & \colorbox{lightorange}{73.92} & \colorbox{lightorange}{1.2696} & \colorbox{lightorange}{47.90} & \colorbox{lightorange}{2.2663} & \colorbox{lightorange}{78.51} & \colorbox{lightyellow}{0.3580} & \colorbox{lightred}{89.00} & \colorbox{lightred}{0.1271} & \colorbox{lightyellow}{84.12} & \colorbox{lightyellow}{0.1706} \\
4Sight (Ours) & \colorbox{lightred}{77.75} & \colorbox{lightred}{1.1834} & \colorbox{lightred}{49.26} & \colorbox{lightred}{2.1560} & \colorbox{lightred}{80.24} & \colorbox{lightorange}{0.3305} & \colorbox{lightorange}{87.84} & \colorbox{lightorange}{0.1473} & \colorbox{lightorange}{85.41} & \colorbox{lightorange}{0.1596} \\
\bottomrule
\end{tabular}
\end{table*}
\begin{figure*}[t]
    \centering
    \includegraphics[width=\linewidth]{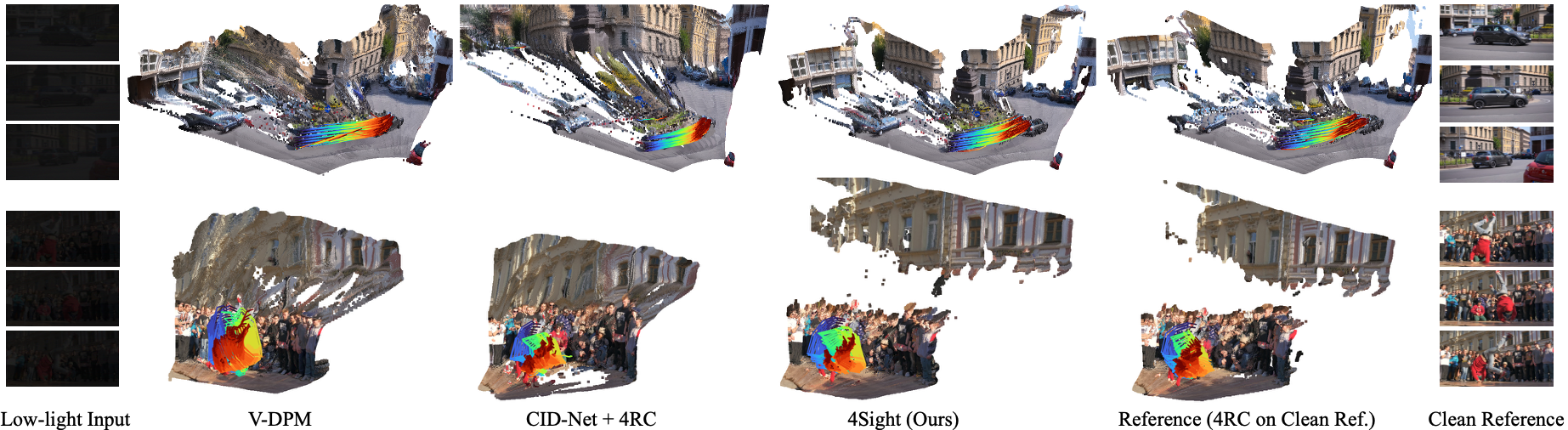}
    \caption{Qualitative 4D reconstruction under low light on DAVIS~\cite{davis}. All methods receive only the low-light video input (left). Reconstructed geometry at the first and last frames is rendered from a novel viewpoint, alongside dynamic object trajectories shown as rainbow-colored paths. Point clouds are colored using the clean frames for better visibility.}
    \label{fig:vis_track}
    \vspace{-2mm}
\end{figure*}

\vspace{2mm}
\noindent\textbf{Feature-relation distillation.}
Unlike point-wise feature matching used in Dark3R~\cite{guo2026dark3r}, we distill pairwise patch relationships following the Gram anchoring~\cite{simeoni2025dinov3}. For each layer $\ell\in\Lambda$ and frame $t$, we $\ell_2$-normalize patch features along the channel dimension and construct a Gram matrix $\mathbf G_{\ell,t}=\bar{\mathbf F}_{\ell,t} \bar{\mathbf F}_{\ell,t}^{\top}$, encoding pairwise cosine similarities. We minimize
\begin{equation}
\mathcal L_{\mathrm{gram}}=
\frac{1}{|\Lambda||\Omega|}
\sum_{\ell\in\Lambda}\sum_{t\in\Omega}
\frac{
\|\mathbf G^{\mathrm S}_{\ell,t}
-\mathbf G^{\mathrm T}_{\ell,t}\|_F^2
}{P^2},
\label{eq:gram_loss}
\end{equation}
where $\Omega$ denotes the sampled frames and $P$ is the number of patch tokens. The student Gram matrices are computed from FR-refined features $\mathbf F'_\ell$, while the teacher matrices use the corresponding clean encoder features $\mathbf F_\ell^{\mathrm T}$. This preserves within-frame feature relationships without requiring individual feature alignment between clean and degraded representations.

\vspace{2mm}
\noindent\textbf{3D motion distillation.}
We distill 3D displacement predictions using a shared randomly selected query frame for teacher and student. To account for scale ambiguity, each model's displacement is normalized by its own median query-frame depth:
$\widehat{\Delta\mathbf X}^{\,m}_{i,t} =\Delta\mathbf X^{m}_{i,t}/ \operatorname{sg}(d_q^m)$,
where $m\in\{\mathrm S,\mathrm T\}$, $d_q^m$ denotes the median query-frame depth, and $\operatorname{sg}$ stops gradients. 
For dynamic sequences, we select query points with the largest normalized teacher motion and minimize a confidence-weighted 3D endpoint error:
\begin{equation}
\mathcal L_{\mathrm{motion}}=
\frac{
\sum_{(i,t)\in\mathcal M}w_{i,t}
\|\widehat{\Delta\mathbf X}^{\mathrm S}_{i,t}
-\widehat{\Delta\mathbf X}^{\mathrm T}_{i,t}\|_2
}{
\sum_{(i,t)\in\mathcal M}w_{i,t}
},
\label{eq:motion_loss}
\end{equation}
where $w_{i,t}$ denotes teacher confidence and $\mathcal M$ contains the selected point-frame pairs, excluding the query frame and low-confidence predictions. For static-scene datasets, we instead supervise all points toward zero displacement with uniform weights, avoiding the distillation of spurious teacher motion.

\vspace{2mm}
\noindent\textbf{Camera distillation.}
We distill camera geometry using the teacher's predicted camera parameters $\hat{\boldsymbol\theta}^{\mathrm T}$ as supervision. The loss combines relative rotation, scale-normalized translation, and field-of-view (FoV) supervision:
\begin{equation}
\begin{aligned}
\mathcal L_{\mathrm{cam}} ={}&
\frac{1}{T-1}\sum_{t=2}^{T}
\Bigg(
\|\mathbf R_t^{\mathrm S}-\mathbf R_t^{\mathrm T}\|_F+\left\|\frac{\mathbf p_t^{\mathrm S}}{d^{\mathrm S}}-\frac{\mathbf p_t^{\mathrm T}}{d^{\mathrm T}}\right\|_2\Bigg)\\&+
\frac{1}{T}\sum_{t=1}^{T}\|\mathbf f_t^{\mathrm S}-\mathbf f_t^{\mathrm T}\|_1,
\end{aligned}
\label{eq:camera_loss}
\end{equation}
where $\mathbf R_t^m$ and $\mathbf p_t^m$ denote the rotation and translation relative to the first-frame camera derived from $\hat{\boldsymbol\theta}^m$, $\mathbf f_t^m$ contains the horizontal and vertical FoVs, and $d^m$ is the median clip depth, with $m\in\{\mathrm S,\mathrm T\}$. The depth scales are detached from gradient computation.

\begin{table*}[t]
\centering
\caption{Video depth and camera pose estimation under synthetic low-light degradation. Red, orange, and yellow highlight the best, second-best, and third-best results in each column, respectively.}
\label{tab:depth_pose}
\setlength{\tabcolsep}{4pt}
\setlength{\fboxsep}{2pt}
\resizebox{\textwidth}{!}{%
\begin{tabular}{l cc cc cc ccc ccc}
\toprule
& \multicolumn{6}{c}{Video Depth}
& \multicolumn{6}{c}{Camera Pose} \\
\cmidrule(lr){2-7}
\cmidrule(lr){8-13}
& \multicolumn{2}{c}{Sintel}
& \multicolumn{2}{c}{Bonn}
& \multicolumn{2}{c}{KITTI}
& \multicolumn{3}{c}{TUM-dynamics}
& \multicolumn{3}{c}{ScanNet} \\
\cmidrule(lr){2-3}
\cmidrule(lr){4-5}
\cmidrule(lr){6-7}
\cmidrule(lr){8-10}
\cmidrule(lr){11-13}
Method
& AbsRel$\downarrow$ & $\delta < 1.25\uparrow$
& AbsRel$\downarrow$ & $\delta < 1.25\uparrow$
& AbsRel$\downarrow$ & $\delta < 1.25\uparrow$
& ATE$\downarrow$ & RPE$_t\downarrow$ & RPE$_r\downarrow$
& ATE$\downarrow$ & RPE$_t\downarrow$ & RPE$_r\downarrow$ \\
\midrule

VGGT~\cite{wang2025vggt}
& 0.4160 & 51.33 & 0.0770 & 92.75 & 0.0889 & 93.74 & 0.0169 & 0.0117 & 0.3333 & 0.0441 & 0.0190 & 0.4279 \\

$\pi^3$~\cite{wang2025pi}
& \colorbox{lightred}{0.2950} & \colorbox{lightred}{65.20} & \colorbox{lightred}{0.0434} & \colorbox{lightred}{97.33} & \colorbox{lightred}{0.0525} & \colorbox{lightred}{97.31} & 0.0147 & \colorbox{lightorange} {0.0100} & \colorbox{lightorange}{0.3191} & 0.0339 & 0.0140 & \colorbox{lightred}{0.3617} \\

DA3~\cite{depthanything3}
& 0.3239 & \colorbox{lightorange}{62.82} & 0.0960 & 89.85 & 0.0744 & 94.72 & 0.0175 & 0.0113 & 0.3308 & 0.0348 & 0.0149 & 0.4158 \\

Any4D~\cite{karhade2025any4d}
& 0.4329 & 50.71 & 0.0665 & 96.43 & 0.1122 & 89.80 & 0.0579 & 0.0364 & 0.9250 & 0.1137 & 0.0553 & 1.8526 \\

V-DPM~\cite{sucar2026vdpm}
& 0.3541 & 57.89
& 0.0533 & \colorbox{lightyellow}{96.95}
& 0.1065 & 90.35
& 0.0156 & 0.0111 & 0.3548
& 0.0431 & 0.0169 & 0.4864 \\

DUSt3R~\cite{dust3r_cvpr24}
& 0.7039 & 40.06
& 0.3336 & 55.96
& 0.2293 & 75.11
& 0.1759 & 0.0811 & 12.0267
& 0.1541 & 0.0991 & 3.4054 \\
MASt3R~\cite{mast3r_eccv24}
& 0.5981 & 44.88
& 0.1877 & 75.18
& 0.1238 & 86.14
& 0.1220 & 0.0834 & 7.7558
& 0.1226 & 0.0738 & 2.0045 \\
Dark3R~\cite{guo2026dark3r}
& 0.5799 & 45.43
& 0.1988 & 73.39
& 0.2001 & 68.74
& 0.1240 & 0.0826 & 3.9560
& 0.1102 & 0.0607 & 1.4571 \\
\midrule
Zero-DCE++~\cite{Zero-DCE++} $+$ 4RC
& 0.4497 & 50.87
& 0.1121 & 87.45
& 0.0969 & 92.22
& 0.0242 & 0.0108 & 0.3486
& 0.0357 & 0.0143 & 0.5640 \\
CID-Net~\cite{Yan_HVICID} $+$ 4RC
& \colorbox{lightorange}{0.3017} & 58.52
& \colorbox{lightorange}{0.0514} & 95.89
& 0.0842 & 94.79
& 0.0209 & 0.0140 & 0.3524
& \colorbox{lightorange}{0.0326} & \colorbox{lightorange}{0.0132} & 0.6612 \\
SDSD-Net~\cite{wang2021sdsd} $+$ 4RC
& 0.4253 & 55.71
& 0.1146 & 87.44
& 0.0906 & 93.32
& \colorbox{lightyellow}{0.0144} & \colorbox{lightred}{0.0098} & \colorbox{lightyellow}{0.3253}
& 0.0339 & 0.0142 & 0.4967 \\
\midrule
4RC~\cite{luo20264rc}
& 0.4312 & \colorbox{lightyellow}{58.88}
& 0.0659 & 94.55
& 0.0904 & 93.15
& 0.0171 & \colorbox{lightyellow}{0.0101} & 0.3313
& \colorbox{lightyellow}{0.0328} & \colorbox{lightyellow}{0.0136} & 0.4154 \\
4RC (LoRA)
& \colorbox{lightyellow}{0.3057} & 56.28
& \colorbox{lightyellow}{0.0525} & \colorbox{lightyellow}{96.95}
& \colorbox{lightorange}{0.0653} & \colorbox{lightorange}{96.30}
& \colorbox{lightorange}{0.0129} & 0.0104 & 0.3291
& 0.0331 & 0.0137 & \colorbox{lightyellow}{0.4108} \\
4Sight (Ours)
& 0.3485 & 56.36
& 0.0537 & \colorbox{lightorange}{97.15}
& \colorbox{lightyellow}{0.0661} & \colorbox{lightyellow}{95.42}
& \colorbox{lightred}{0.0121} & 0.0102 & \colorbox{lightred}{0.3180}
& \colorbox{lightred}{0.0315} & \colorbox{lightred}{0.0128} & \colorbox{lightorange}{0.3958} \\

\bottomrule
\end{tabular}%
}
\end{table*}
\begin{figure*}[t]
    \centering
    \includegraphics[width=0.9\linewidth]{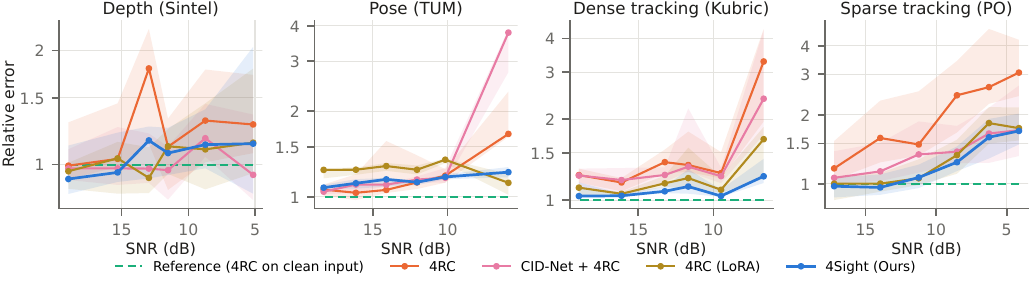}
    \caption{Robustness to noise level. Lower and flatter is better. Errors are relative to the reference, frozen 4RC on the clean version of the same clip (1 = clean-input performance). Metrics: AbsRel (Sintel), ATE (TUM), EPE (Kubric, PO).}
    \label{fig:severity}
    \vspace{-2mm}
\end{figure*}

\section{Experiments}
\label{sec:exp}
\noindent\textbf{Low-light synthesis.}
Given the limited availability of real low-light benchmarks with full 4D ground truth, we use ELVIS~\cite{Lin2026ELVIS} to synthesize degradations for both training and evaluation. 
ELVIS samples exposure, shot, read, quantization and banding noise, and blur parameters from a bank of 17k degradation profiles estimated from real low-light videos across four datasets: DID~\cite{Fu_2023_ICCV}, SDSD~\cite{wang2021sdsd}, BVI-RLV~\cite{lin2024bvirlv}, and LMOT~\cite{wang2024lmot}. Degradations are applied to RGB frames at native resolution, preserving all ground truth. We additionally evaluate on the real low-light 3D benchmark of Dark3R~\cite{guo2026dark3r} (\Cref{fig:vis_dark3r} and~\cref{tab:dark3r}) and a professionally filmed real low-light footage (\Cref{fig:teaser}).

\vspace{1mm}
\noindent\textbf{Benchmarks and baselines.}
Following 4RC~\cite{luo20264rc} settings, we evaluate video depth on Sintel~\cite{sintel}, Bonn~\cite{bonn}, and KITTI~\cite{kitti} (AbsRel, $\delta<1.25$), camera pose on TUM-dynamics~\cite{tum} and ScanNet~\cite{dai2017scannet} (ATE, RPE$_t$, RPE$_r$), and dense tracking on Kubric~\cite{greff2021kubric} and Waymo~\cite{waymo} and sparse tracking on PointOdyssey~\cite{pointodyssey}, ADT~\cite{adt}, and PStudio~\cite{pstudio} (APD, EPE), using synthetically degraded test inputs. We compare against feed-forward 3D/4D reconstruction models, 3D trackers, and enhancement-then-reconstruction two-stage pipelines. For the latter, we apply the image enhancers Zero-DCE++~\cite{Zero-DCE++} (unsupervised) and CID-Net~\cite{Yan_HVICID}, and the video enhancer SDSD-Net~\cite{wang2021sdsd}, before 4RC. CID-Net and SDSD-Net are retrained on the same ELVIS degradations as 4Sight, while Zero-DCE++ uses its released weights. For Dark3R, we use its released weights with MASt3R's dense global alignment. We also include LoRA-adapted 4RC trained on the same data. 

\vspace{1mm}\noindent\textbf{Training.}
We train on the seven 4RC datasets~\cite{luo20264rc} (PointOdyssey, Dynamic Replica, Kubric, Waymo, DL3DV, ScanNet++, and MVS-Synth) using the original sampling ratios. With the 4RC backbone and heads frozen, DCE and FR in total add only 9.6M trainable parameters (0.63\% of 4RC), alongside a frozen 11.2M-parameter VDP-Net. We use LoRA (rank 8, $\alpha=16$), $\lambda_g=3$, $\lambda_m=20$, and $\lambda_c=0.1$, and train with AdamW (learning rate $10^{-4}$) for 100k iterations on a single NVIDIA GH200. Further implementation details are in Supp.~Sec.~A.

\subsection{4D Reconstruction}

\noindent\textbf{3D tracking.}
\Cref{tab:tracking} shows that enhancing the input recovers little of the tracking accuracy. Retrained on our degradations, CID-Net reduces Kubric EPE only slightly (2.05 to 1.94), and both CID-Net and SDSD-Net increase Waymo EPE compared with 4RC on degraded inputs. 4Sight reduces the EPE of 4RC by 28--45\% across all five datasets and ranks first or second on every metric, with the largest APD gains on Kubric (15.8 points) and PO (12.4 points). V-DPM remains stronger on PO EPE and PStudio, and 4RC with LoRA on ADT, but both fall clearly behind 4Sight on dense tracking.

\Cref{fig:vis_track} further compares 4D reconstructions qualitatively on DAVIS videos under our synthetic low-light. Although V-DPM and CID-Net\,+\,4RC recover object trajectories, their reconstructed geometry is severely distorted. In the top row, both methods stretch the buildings along the viewing rays, and CID-Net\,+\,4RC folds the left building into the street. In the bottom row, both bend the background building towards the crowd into a curved surface. CID-Net brightens the frames but leaves residual noise and color shifts, which propagate into the 4RC reconstruction. In contrast, 4Sight keeps the building planar and behind the crowd, recovers the layout of the roundabout, and produces trajectories close to those of 4RC on clean input (reference). Additional quantitative and qualitative results are in Supp.~Secs.~B and C.

\noindent\textbf{Depth and camera pose estimation.} 
As shown in~\cref{tab:depth_pose}, 4Sight reduces depth AbsRel relative to 4RC by 19\%, 19\%, and 27\% on Sintel, Bonn, and KITTI, respectively. While $\pi^3$ achieves the best depth accuracy, it uses more than twice the 3D training data, noted by 4RC~\cite{luo20264rc}, whose training datasets we also adopt. Enhancement is most effective for depth. CID-Net achieves lower Sintel AbsRel than 4Sight (0.302 vs.\ 0.349), but worsens TUM pose estimation relative to 4RC (ATE 0.0209 vs.\ 0.0171). In contrast, 4Sight achieves the lowest ATE on both TUM-dynamics (0.0121, a 29\% reduction over 4RC) and ScanNet. The adaptation modules also transfer beyond 4RC. Applying DCE and FR to a frozen $\pi^3$ with the same training recipe improves low-light depth and real-world pose by 9\% and 20\%, respectively, over LoRA fine-tuning (Supp.~Sec.~B).

\noindent\textbf{Robustness to noise level.} \Cref{fig:severity} reports errors relative to 4RC on the clean version of the same clip, as a function of SNR, measured in the sRGB domain against brightness-matched clean frames. As SNR decreases, the error of 4RC rises steeply for tracking, and enhancement does not prevent this: CID-Net\,+\,4RC degrades sharply in pose and tracking at the lowest SNR. 4Sight stays closest to clean-input performance across all four tasks, with the flattest curves on dense and sparse tracking.

\begin{figure}[t]
    \centering
    \includegraphics[width=\linewidth]{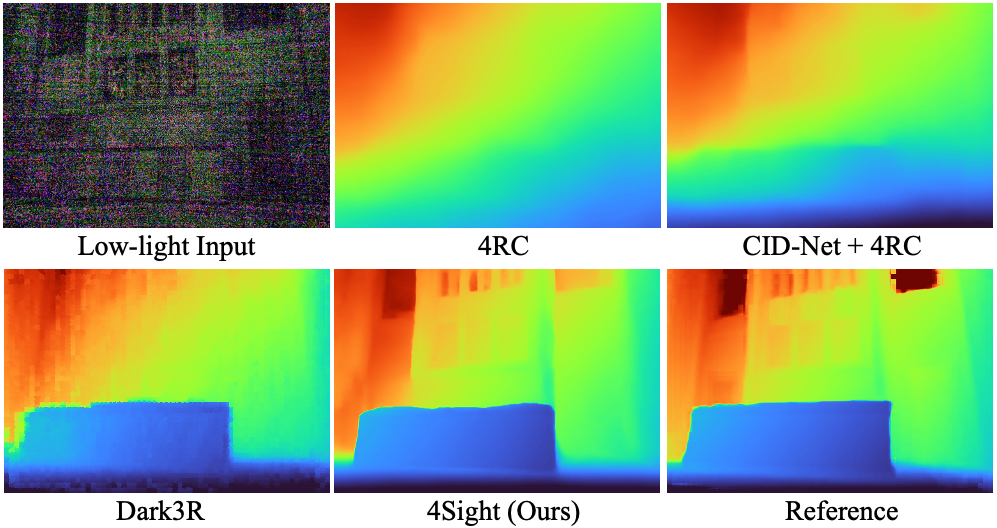}
    \caption{Depth on a real low-light capture from the Dark3R~\cite{guo2026dark3r}. 4RC and CID-Net\,+\,4RC lose the scene structure, and Dark3R recovers the layout with blocky artifacts. 4Sight, which is trained only on synthetic degradations and sees no Dark3R data, recovers the foreground object and the window structure most clearly.}
    \label{fig:vis_dark3r}
\end{figure}

\vspace{1mm}
\noindent\textbf{Real low-light evaluation.} We further evaluate generalization on real low-light captures. On professionally filmed footage (\cref{fig:teaser}), 4Sight suppresses noise in the reconstructed geometry and produces the most coherent depth and trajectories among the compared methods. For quantitative evaluation, we use Dark3R's low-light 3D benchmark~\cite{guo2026dark3r}, unseen during training by all feed-forward models, whereas Dark3R's released weights are trained on it. Although CID-Net and 4Sight use the same synthetic ELVIS degradations for training, only 4Sight recovers the scene structure in~\cref{fig:vis_dark3r}: 4RC and CID-Net\,+\,4RC produce over-smoothed depth that misses the foreground object, while Dark3R recovers the coarse layout with blocky artifacts. \Cref{tab:dark3r} further shows that enhancement increases 4RC's ATE from 0.097 to 0.125, whereas 4Sight reduces it to 0.059 and achieves the lowest relative pose errors among feed-forward methods. Dark3R remains more accurate, as it takes raw input, is trained on this dataset and optimizes each scene; with sRGB input, its ATE (0.052) is close to that of 4Sight. 
Further real low-light evaluations and failure cases are in Supp.~Secs.~B and C.

\begin{table}[t]
\centering
\caption{
Camera pose estimation on the real low-light Dark3R~\cite{guo2026dark3r}. 
}
\label{tab:dark3r}
\footnotesize
\setlength{\tabcolsep}{6pt}
\begin{tabular}{l c ccc}
\toprule
Method & Input & ATE$\downarrow$ & RPE$_t\downarrow$ & RPE$_r\downarrow$ \\
\midrule
\multicolumn{5}{l}{\textit{Feed-forward}} \\
VGGT~\cite{wang2025vggt} & sRGB & 0.154 & 0.150 & 0.676 \\
DA3~\cite{depthanything3} & sRGB & 0.157 & 0.153 & 0.534 \\
$\pi^3$~\cite{wang2025pi} & sRGB & 0.103 & 0.097 & \colorbox{lightyellow}{0.369} \\
V-DPM~\cite{sucar2026vdpm} & sRGB & 0.170 & 0.136 & 0.718 \\
CID-Net~\cite{Yan_HVICID} $+$ 4RC &sRGB & 0.125 & 0.096 & 0.491 \\
4RC~\cite{luo20264rc} & sRGB & \colorbox{lightyellow}{0.097} & \colorbox{lightyellow}{0.079} & 0.395 \\
4RC (LoRA) & sRGB & \colorbox{lightred}{{0.055}} & \colorbox{lightorange}{0.051} & \colorbox{lightorange}{0.315} \\
4Sight (Ours) & sRGB & \colorbox{lightorange}{0.059} & \colorbox{lightred}{{0.049}} & \colorbox{lightred}{{0.278}} \\
\midrule
\multicolumn{5}{l}{\textit{Per-scene optimisation}} \\
Dark3R                  & sRGB & 0.052 & 0.042 & 0.226 \\
Dark3R                  & RAW  & 0.032 & 0.018 & 0.106 \\
\bottomrule
\end{tabular}
\vspace{-4mm}
\end{table}

\subsection{Ablation Studies}
\noindent\textbf{Components.} In \cref{tab:ablation_components}, adding degradation conditioning to LoRA (DCE) improves tracking on both datasets, raising Kubric APD from 73.92 to 77.23 and reducing PO EPE from 0.358 to 0.334, while adding FR gives the best APD on both. Table~\ref{tab:ablation_components}(b) supports our choice of degradation parameters. Removing blur parameters from DCE gives the lowest Kubric APD among conditioning variants (75.80), conditioning FR on all nine parameters is also worse (76.11), and removing conditioning from FR or both modules lowers Kubric APD by 1.1--1.4 points. Camera pose on TUM varies little across variants (ATE 0.0116--0.0129), indicating that conditioning mainly benefits tracking.

\noindent\textbf{Losses.} \Cref{tab:ablation_losses} shows a trade-off between tasks. Training with $\mathcal L_{\mathrm{depth}}$ alone gives the best Sintel depth (AbsRel 0.308) and TUM pose but weaker tracking. Among the distillation terms, removing $\mathcal L_{\mathrm{cam}}$ causes the largest drops, raising TUM ATE from 0.0121 to 0.0150 and lowering Kubric APD from 77.75 to 74.18, followed by $\mathcal L_{\mathrm{motion}}$ (75.28) and $\mathcal L_{\mathrm{gram}}$ (76.12). Ground-truth depth supervision remains important for sparse tracking, as removing it lowers PO APD to 77.85. The full objective gives the best Kubric tracking at some cost to depth accuracy, favoring the task that separates 4D reconstruction from per-frame geometry.

\begin{table}[t]
\centering
\caption{Ablation under synthetic low-light degradation. In (b), each module receives the clip-level parameters $\hat\phi_c$, the blur parameters $\hat\phi_b$, both, or none (\ding{55}); ``--'' means the module is not used.}
\label{tab:ablation_components}
\small
\setlength{\tabcolsep}{3pt}
\resizebox{\columnwidth}{!}{%
\begin{tabular}{l cc cc cc c}
\toprule
& \multicolumn{2}{c}{Conditioning} & \multicolumn{2}{c}{Kubric} & \multicolumn{2}{c}{PO} & TUM \\
\cmidrule(lr){2-3} \cmidrule(lr){4-5} \cmidrule(lr){6-7} \cmidrule(lr){8-8}
Method & DCE & FR & APD$\uparrow$ & EPE$\downarrow$ & APD$\uparrow$ & EPE$\downarrow$ & ATE$\downarrow$ \\
\midrule
Frozen 4RC & -- & -- & 62.00 & 2.0525 & 67.84 & 0.6056 & 0.0171 \\
\midrule
\multicolumn{8}{l}{\textit{(a) Components}} \\
LoRA & -- & -- & 73.92 & 1.2696 & 78.51 & 0.3580 & 0.0129 \\
LoRA + FR & -- & $\hat\phi_c$ & 76.42 & 1.2212 & \colorbox{lightyellow}{80.03} & 0.3345 & 0.0122 \\
DCE (LoRA + cond.) & $\hat\phi_c,\hat\phi_b$ & -- & \colorbox{lightorange}{77.23} & \colorbox{lightred}{1.1783} & \colorbox{lightorange}{80.18} & 0.3341 & \colorbox{lightyellow}{0.0120} \\
\midrule
\multicolumn{8}{l}{\textit{(b) Conditioning inputs}} \\
& \ding{55} & \ding{55} & \colorbox{lightyellow}{76.69} & \colorbox{lightyellow}{1.2193} & 79.88 & 0.3344 & \colorbox{lightred}{0.0116} \\
& $\hat\phi_c$ & $\hat\phi_c$ & 75.80 & 1.2296 & 78.85 & 0.3579 & \colorbox{lightorange}{0.0119} \\
& $\hat\phi_c,\hat\phi_b$ & \ding{55} & 76.40 & 1.2347 & 79.70 & \colorbox{lightred}{0.3221} & \colorbox{lightyellow}{0.0120} \\
& $\hat\phi_c,\hat\phi_b$ & $\hat\phi_c,\hat\phi_b$ & 76.11 & 1.2436 & 79.57 & \colorbox{lightorange}{0.3304} & 0.0123 \\
\midrule
Full (DCE + FR) & $\hat\phi_c,\hat\phi_b$ & $\hat\phi_c$ & \colorbox{lightred}{77.75} & \colorbox{lightorange}{1.1834} & \colorbox{lightred}{80.24} & \colorbox{lightyellow}{0.3305} & 0.0121 \\
\bottomrule
\end{tabular}%
}
\end{table}

\begin{table}[t]
\centering
\caption{Loss ablation under synthetic low-light degradation.}
\label{tab:ablation_losses}
\footnotesize
\setlength{\tabcolsep}{4pt}
\resizebox{\columnwidth}{!}{%
\begin{tabular}{l c c cc c}
\toprule
& Sintel & TUM & \multicolumn{2}{c}{Kubric} & PO \\
\cmidrule(lr){2-2} \cmidrule(lr){3-3} \cmidrule(lr){4-5} \cmidrule(lr){6-6}
Training & AbsRel$\downarrow$ & ATE$\downarrow$ & APD$\uparrow$ & EPE$\downarrow$ & APD$\uparrow$ \\
\midrule
$\mathcal L_{\mathrm{depth}}$ only & \colorbox{lightred}{0.3078} & \colorbox{lightred}{0.0113} & 74.39 & 1.2415 & 79.26 \\
\midrule
w/o $\mathcal L_{\mathrm{depth}}$ & 0.3504 & \colorbox{lightyellow}{0.0125} & \colorbox{lightorange}{76.57} & 1.2474 & 77.85 \\
w/o $\mathcal L_{\mathrm{gram}}$ & \colorbox{lightorange}{0.3427} & \colorbox{lightorange}{0.0121} & \colorbox{lightyellow}{76.12} & \colorbox{lightorange}{1.1899} & \colorbox{lightyellow}{80.01} \\
w/o $\mathcal L_{\mathrm{motion}}$ & 0.3605 & 0.0126 & 75.28 & \colorbox{lightyellow}{1.2271} & 79.74 \\
w/o $\mathcal L_{\mathrm{cam}}$ & 0.3488 & 0.0150 & 74.18 & 1.2344 & \colorbox{lightred}{80.36} \\
\midrule
Full & \colorbox{lightyellow}{0.3485} & \colorbox{lightorange}{0.0121} & \colorbox{lightred}{77.75} & \colorbox{lightred}{1.1834} & \colorbox{lightorange}{80.24} \\
\bottomrule
\end{tabular}%
}
\vspace{-4mm}
\end{table}


\section{Conclusion}

We presented 4Sight, a parameter-efficient framework for feed-forward 4D reconstruction from low-light RGB video. Combining a degradation-conditioned encoder, feature refinement, and Clean-Twin Distillation, it adapts a pretrained model with its backbone and heads frozen. 4Sight reduces 4RC's tracking error by 28--45\% across five benchmarks, improves depth and pose, and generalizes zero-shot to real low-light captures, reducing pose error by 39\%. Gains over LoRA remain task-dependent, while real low-light depth and tracking lack quantitative ground truth. Collecting real low-light 4D benchmarks is an important next step.

\section*{Acknowledgments}
This work was supported by the UKRI MyWorld Strength in Places Programme (SIPF00006/1).

{
    \small
    \bibliographystyle{ieeenat_fullname}
    \bibliography{main}
}


\end{document}


\maketitle

\appendix

\section{Implementation details}
\subsection{Architecture Details}

\begin{figure}[th]
    \centering
    \vspace{-4mm}
    \includegraphics[width=\linewidth]{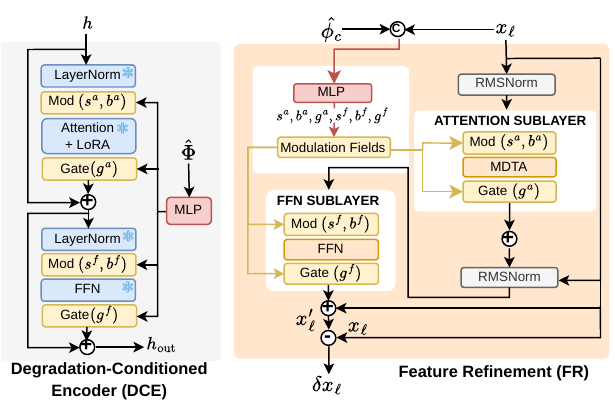}
    \caption{Detailed architectures of the Degradation-Conditioned Encoder (DCE) and Feature Refinement (FR). DCE applies degradation-conditioned modulation and gating within the pretrained encoder, while FR generates spatially varying modulation fields to refine features. }
    \label{fig:dec_fr}
    \vspace{-2mm}
\end{figure}

\noindent
As illustrated in \cref{fig:dec_fr}, DCE uses a shared MLP to generate modulation and residual gating parameters from the estimated degradation profile and learned block embeddings, while LoRA adapts the attention projections. FR combines clip-level degradation descriptors with local features to generate spatially varying modulation fields. The frozen LayerScale operations in DCE and the output projection and restoration in FR are omitted from the diagram for clarity.

\subsection{Computational Efficiency and Evaluation}
\noindent\textbf{Runtime and parameter efficiency.}
Our proposed DCE and FR add 9.6M trainable parameters (0.63\% of the 1.52B-parameter 4RC), plus the frozen 11.2M-parameter VDP-Net.
On a single GH200, 4Sight reconstructs a 120-frame Dark3R test clip in one forward pass in 42.3\,s
(0.35\,s per frame), compared with 42.0\,s for 4RC, i.e.\ only 0.3\,s (0.7\%) overhead, including VDP-Net.
Importantly, Dark3R's official pipeline, which combines pairwise inference and per-scene optimization, takes 19--21\,min on the same clips with sRGB input (16--19\,min with RAW input), making 4Sight about 28$\times$ faster.

\vspace{2mm}
\noindent\textbf{Evaluation setting.}
In the main paper Tables~1 and~2, all methods receive the same synthetically degraded sRGB frames, including Dark3R in Table~2.
Feed-forward reconstruction and tracking baselines use their released weights unless otherwise specified. Among the evaluated methods, Dark3R is explicitly trained on the Dark3R benchmark's training split.
For the two-stage baselines, Zero-DCE++ uses its released unsupervised weights, while all other image-based and video-based enhancement methods are trained on the same ELVIS-degraded data as 4Sight. The enhanced frames are then passed to frozen 4RC. 4RC (LoRA), $\pi^3$ (LoRA) and $\pi^3$ with our DCE and FR are trained with the same data and recipe as 4Sight.

\section{Additional quantitative results}
\subsection{Generalization to Other Backbones}
We integrate our DCE and FR modules into a frozen $\pi^3$~\cite{wang2025pi}. DCE applies rank-8 LoRA and degradation-conditioned modulation to all 24 encoder and 36 decoder blocks, with cross-frame attention performed in the decoder. A single FR adapter refines the decoder output tokens, yielding 6.5M trainable parameters. We use the same training data, ELVIS degradations, VDP-Net estimates $\hat{\boldsymbol\Phi}$, and losses as 4Sight, excluding motion distillation since $\pi^3$ has no motion head. \Cref{tab:pi3_generality} shows reduced AbsRel on Sintel and KITTI and improved ATE on TUM-dynamics and ScanNet over pretrained $\pi^3$. On Sintel, DCE and FR reduce AbsRel by 9.3\% over LoRA fine-tuning (0.2970 to 0.2693). On the real Dark3R benchmark (\cref{tab:supp_real_depth_pose}), they reduce ATE by 20.4\% over pretrained $\pi^3$ (0.103 to 0.082) and 8.9\% over LoRA fine-tuning (0.090 to 0.082). Depth estimation on Bonn and ViViD++ remains challenging, with neither adaptation consistently outperforming the pretrained model.

\begin{table*}[t!]
\centering
\caption{Generalization to other backbones. Our modules (DCE and FR) are attached to a frozen $\pi^3$~\cite{wang2025pi}, compared with pretrained $\pi^3$ and $\pi^3$ fine-tuned with LoRA on the same data. Video depth and camera pose under synthetic low-light degradation.}
\label{tab:pi3_generality}
\small
\setlength{\tabcolsep}{4pt}
\setlength{\fboxsep}{2pt}
\resizebox{\textwidth}{!}{%
\begin{tabular}{l cc cc cc ccc ccc}
\toprule
& \multicolumn{6}{c}{Video Depth} & \multicolumn{6}{c}{Camera Pose} \\
\cmidrule(lr){2-7}\cmidrule(lr){8-13}
& \multicolumn{2}{c}{Sintel} & \multicolumn{2}{c}{Bonn} & \multicolumn{2}{c}{KITTI} & \multicolumn{3}{c}{TUM-dynamics} & \multicolumn{3}{c}{ScanNet} \\
\cmidrule(lr){2-3}\cmidrule(lr){4-5}\cmidrule(lr){6-7}\cmidrule(lr){8-10}\cmidrule(lr){11-13}
Method & AbsRel$\downarrow$ & $\delta < 1.25\uparrow$ & AbsRel$\downarrow$ & $\delta < 1.25\uparrow$ & AbsRel$\downarrow$ & $\delta < 1.25\uparrow$ & ATE$\downarrow$ & RPE$_t\downarrow$ & RPE$_r\downarrow$ & ATE$\downarrow$ & RPE$_t\downarrow$ & RPE$_r\downarrow$ \\
\midrule
$\pi^3$~\cite{wang2025pi}
& 0.2950 & 65.20
& 0.0434 & 97.33
& 0.0525 & 97.31
& 0.0147 & 0.0100 & 0.3191
& 0.0339 & 0.0140 & 0.3617 \\
$\pi^3$  (LoRA)
& 0.2970 & 68.66
& 0.0480 & 97.11
& 0.0473 & 97.57
& 0.0156 & 0.0108 & 0.3289
& 0.0335 & 0.0138 & 0.3812 \\
$\pi^3$  $+$ (Our DCE and FR)
& 0.2693 & 68.01
& 0.0481 & 97.14
& 0.0469 & 97.51
& 0.0146 & 0.0103 & 0.3132
& 0.0325 & 0.0139 & 0.3678 \\
\bottomrule
\end{tabular}%
}
\end{table*}

\begin{table*}[t]
\centering
\vspace{-1mm}
\caption{Video depth and camera pose estimation on ViViD++~\cite{lee2022vivid++} and Dark3R~\cite{guo2026dark3r} datasets. All methods use the same 8-bit sRGB inputs. Red, orange, and yellow highlight the best, second-best, and third-best feed-forward results, respectively. Dark3R uses per-scene optimization and is trained on its benchmark's training split and therefore is excluded from ranking.}
\label{tab:supp_real_depth_pose}
\footnotesize
\setlength{\tabcolsep}{4pt}
\setlength{\fboxsep}{2pt}
\resizebox{\textwidth}{!}{%
\begin{tabular}{l cc ccc cc ccc}
\toprule
& \multicolumn{5}{c}{ViViD++} & \multicolumn{5}{c}{Dark3R} \\
\cmidrule(lr){2-6}\cmidrule(lr){7-11}
& \multicolumn{2}{c}{Video Depth} & \multicolumn{3}{c}{Camera Pose} & \multicolumn{2}{c}{Video Depth} & \multicolumn{3}{c}{Camera Pose} \\
\cmidrule(lr){2-3}\cmidrule(lr){4-6}\cmidrule(lr){7-8}\cmidrule(lr){9-11}
Method & AbsRel$\downarrow$ & $\delta<1.25\uparrow$ & ATE$\downarrow$ & RPE$_t\downarrow$ & RPE$_r\downarrow$ & AbsRel$\downarrow$ & $\delta<1.25\uparrow$ & ATE$\downarrow$ & RPE$_t\downarrow$ & RPE$_r\downarrow$ \\
\midrule
VGGT~\cite{wang2025vggt} & 0.4596 & 58.01 & 0.1463 & 0.1811 & 5.9333 & 0.1415 & 81.59 & 0.154 & 0.150 & 0.676 \\
DA3~\cite{depthanything3} & 0.4487 & 62.08 & \colorbox{lightred}{0.0991} & \colorbox{lightred}{0.1161} & 8.0075 & 0.1102 & 88.22 & 0.157 & 0.153 & 0.534 \\
Any4D~\cite{karhade2025any4d} & 0.4920 & 56.88 & 0.2277 & 0.2378 & 6.3527 & 0.2040 & 71.25 & 1.043 & 0.914 & 9.872 \\
V-DPM~\cite{sucar2026vdpm} & \colorbox{lightred}{0.4357} & \colorbox{lightred}{64.03} & 0.1267 & 0.1398 & 5.2301 & 0.1269 & 83.57 & 0.170 & 0.136 & 0.718 \\
\midrule
SDSD-Net~\cite{wang2021sdsd} $+$ 4RC & 0.4508 & 58.29 & 0.1178 & 0.1307 & \colorbox{lightorange}{4.9549} & 0.1188 & 86.51 & 0.119 & 0.112 & 0.559 \\
BVI-Mamba~\cite{huang2025bvimamba} $+$ 4RC & 0.4530 & 57.60 & 0.1362 & 0.1494 & 5.1595 & 0.1433 & 83.41 & 0.306 & 0.205 & 0.980 \\
CID-Net~\cite{Yan_HVICID} $+$ 4RC & 0.4379 & 58.85 & \colorbox{lightyellow}{0.1132} & 0.1312 & \colorbox{lightred}{4.9131} & 0.1087 & 90.71 & 0.125 & 0.096 & 0.491 \\
Zero-DCE++~\cite{Zero-DCE++} $+$ 4RC & 0.4499 & 59.09 & 0.1194 & 0.1350 & \colorbox{lightyellow}{5.1221} & 0.1260 & 85.55 & 0.130 & 0.098 & 0.509 \\
\midrule
$\pi^3$~\cite{wang2025pi} & 0.4907 & 54.08 & 0.1336 & 0.1638 & 6.0872 & 0.0990 & 86.93 & 0.103 & 0.097 & 0.369 \\
$\pi^3$ (LoRA) & 0.4818 & 58.03 & 0.1171 & 0.1535 & 6.1991 & \colorbox{lightorange}{0.0577} & \colorbox{lightred}{96.68} & 0.090 & 0.101 & 0.421 \\
$\pi^3$ + (Our DCE and FR) & 0.5000 & 55.12 & 0.1163 & 0.1507 & 6.0844 & \colorbox{lightred}{0.0541} & \colorbox{lightorange}{96.55} & \colorbox{lightyellow}{0.082} & 0.091 & \colorbox{lightyellow}{0.366} \\
\midrule
4RC~\cite{luo20264rc} & \colorbox{lightyellow}{0.4370} & 59.77 & 0.1164 & \colorbox{lightyellow}{0.1293} & 5.1343 & 0.1122 & 85.05 & 0.097 & \colorbox{lightyellow}{0.079} & 0.395 \\
4RC (LoRA) & \colorbox{lightorange}{0.4366} & \colorbox{lightorange}{63.21} & \colorbox{lightorange}{0.1118} & 0.1360 & 5.7014 & 0.0741 & 90.54 & \colorbox{lightred}{0.055} & \colorbox{lightorange}{0.051} & \colorbox{lightorange}{0.315} \\
4Sight (Ours) & 0.4379 & \colorbox{lightyellow}{63.10} & 0.1135 & \colorbox{lightorange}{0.1234} & 5.1425 & \colorbox{lightyellow}{0.0699} & \colorbox{lightyellow}{91.20} & \colorbox{lightorange}{0.059} & \colorbox{lightred}{0.049} & \colorbox{lightred}{0.278} \\
\midrule
\multicolumn{11}{l}{\textit{Per-scene optimization}} \\
Dark3R~\cite{guo2026dark3r} & 0.4498 & 57.46 & 0.2486 & 0.2447 & 9.0237 & 0.1364 & 85.37 & 0.052 & 0.042 & 0.226 \\
\bottomrule
\end{tabular}%
}
\vspace{-2mm}
\end{table*}

\subsection{Additional Benchmark Evaluation}

Following DarkVGGT~\cite{Kweon2026DarkVGGTST}, we evaluate 4Sight on three dark ViViD++~\cite{lee2022vivid++} sequences, \textit{indoor\_aggresive\_dark}, \textit{indoor\_unstable\_dark}, and \textit{outdoor\_robust\_night2}. The indoor sequences are extremely dark (over 99\% of RGB pixels are zero), limiting the information available to RGB-only methods (see~\cref{fig:fail_vivid}), whereas DarkVGGT additionally uses thermal input. Thus, ViViD++ results should be interpreted with care. All methods in \cref{tab:supp_real_depth_pose} use the same 8-bit sRGB inputs, without RAW data. On ViViD++, 4Sight improves 4RC's depth accuracy ($\delta<1.25$: 59.77 to 63.10) and reduces its relative translation error (0.1293 to 0.1234), while other metrics remain comparable. On Dark3R, it reduces 4RC's AbsRel from 0.1122 to 0.0699 and ATE from 0.097 to 0.059, achieving the lowest relative pose errors among feed-forward methods.


\begin{figure*}[t]
    \centering
    \includegraphics[width=\textwidth]{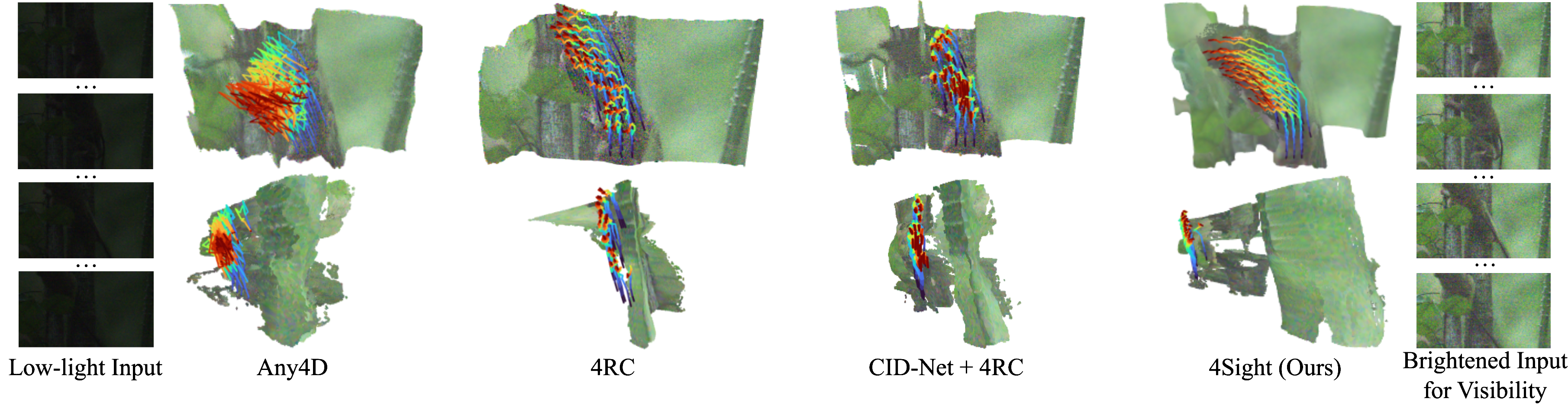}
    \caption{Additional 3D reconstruction and tracking visualizations under low-light conditions, viewed from rotated side perspectives. 4Sight produces more coherent geometry and smoother trajectories than competing methods.}
    \label{fig:multiview_teaser}
    \vspace{-2mm}
\end{figure*}

\begin{figure*}[t]
    \centering
    \includegraphics[width=\textwidth]{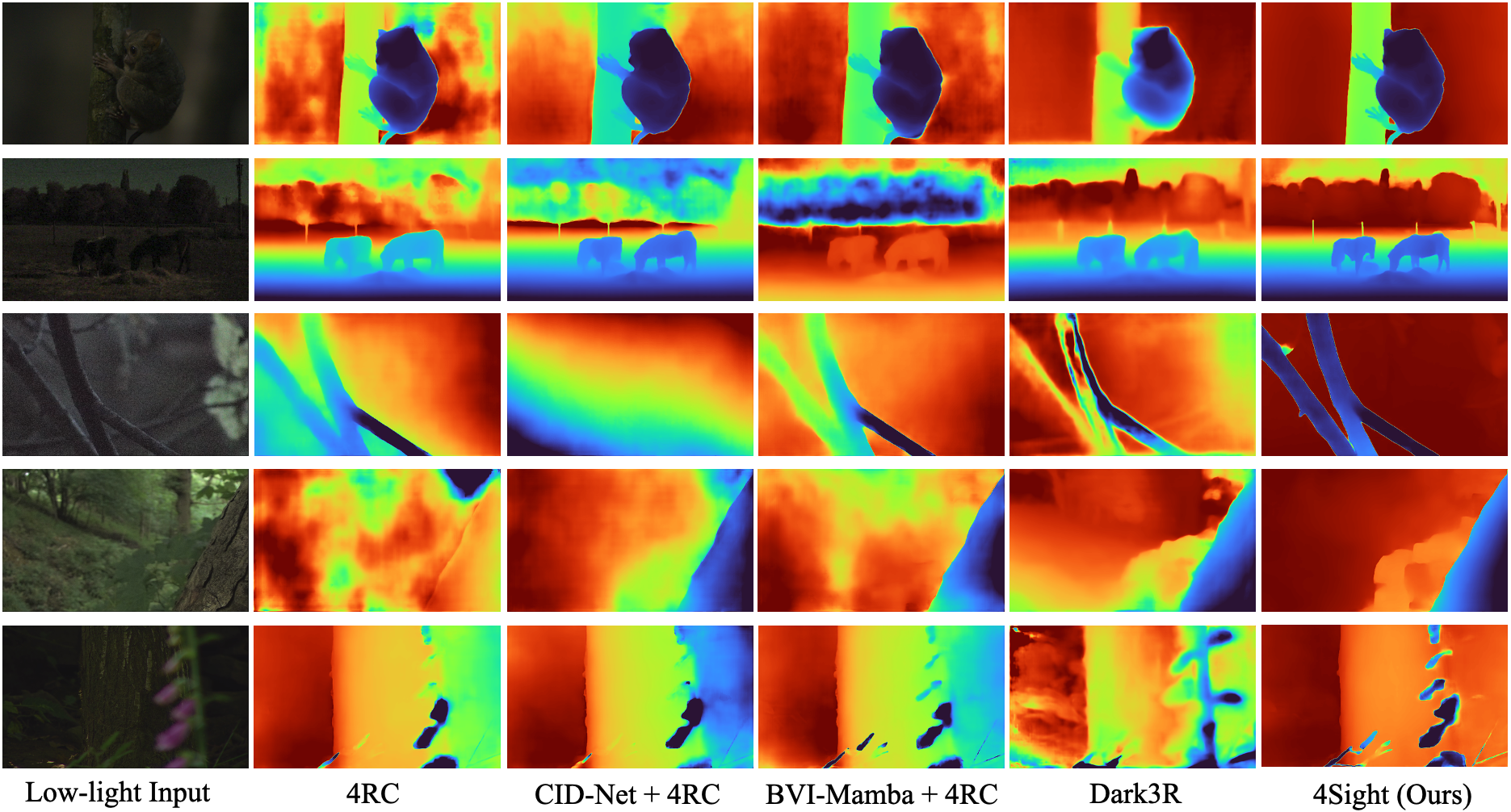}
    \caption{Qualitative depth estimation on real low-light footage.}
    \label{fig:real_depth}
        \vspace{-2mm}
\end{figure*}

\section{Additional Qualitative Results}

\subsection{Real Low-light Reconstruction}
\noindent\textbf{3D Reconstruction and Tracking.}
In addition to Fig.~1 of the main paper, we visualize the predicted 3D point maps from rotated side viewpoints in \cref{fig:multiview_teaser}. Unlike synthesized novel views, these renderings directly show predicted 3D point maps and trajectories. From these viewpoints, parts of the animal and its trajectories may be occluded by the tree trunk.

\vspace{2mm}
\noindent\textbf{Depth Estimation.}
We also evaluate depth estimation on unseen, professionally filmed real low-light footage (\cref{fig:real_depth}). The bottom three sequences were captured at high sensor gain, where noise rather than insufficient brightness is the primary challenge. 4Sight produces cleaner and more coherent depth maps, with sharper object boundaries and better foreground-background separation, particularly around the tarsier and tree branches. In contrast, two-stage enhancement-then-reconstruction pipelines and Dark3R exhibit noticeable artifacts and spatially inconsistent depth predictions. In the horse scene (second row), BVI-Mamba\,+\,4RC incorrectly places the distant trees and sky in front of the horses, reversing the depth ordering. CID-Net\,+\,4RC also exhibits similar incorrect depth. These results suggest that improving image visibility alone does not necessarily recover reliable geometric representations under low-light noise. Although thin structures such as the flower stalk (bottom row) remain challenging for all methods, 4Sight better preserves the fine foreground leaf structures and their separation from the background (middle-bottom region of the figure).

\begin{figure*}[t]
    \vspace{-3mm}
    \centering
    \includegraphics[width=0.95\textwidth]{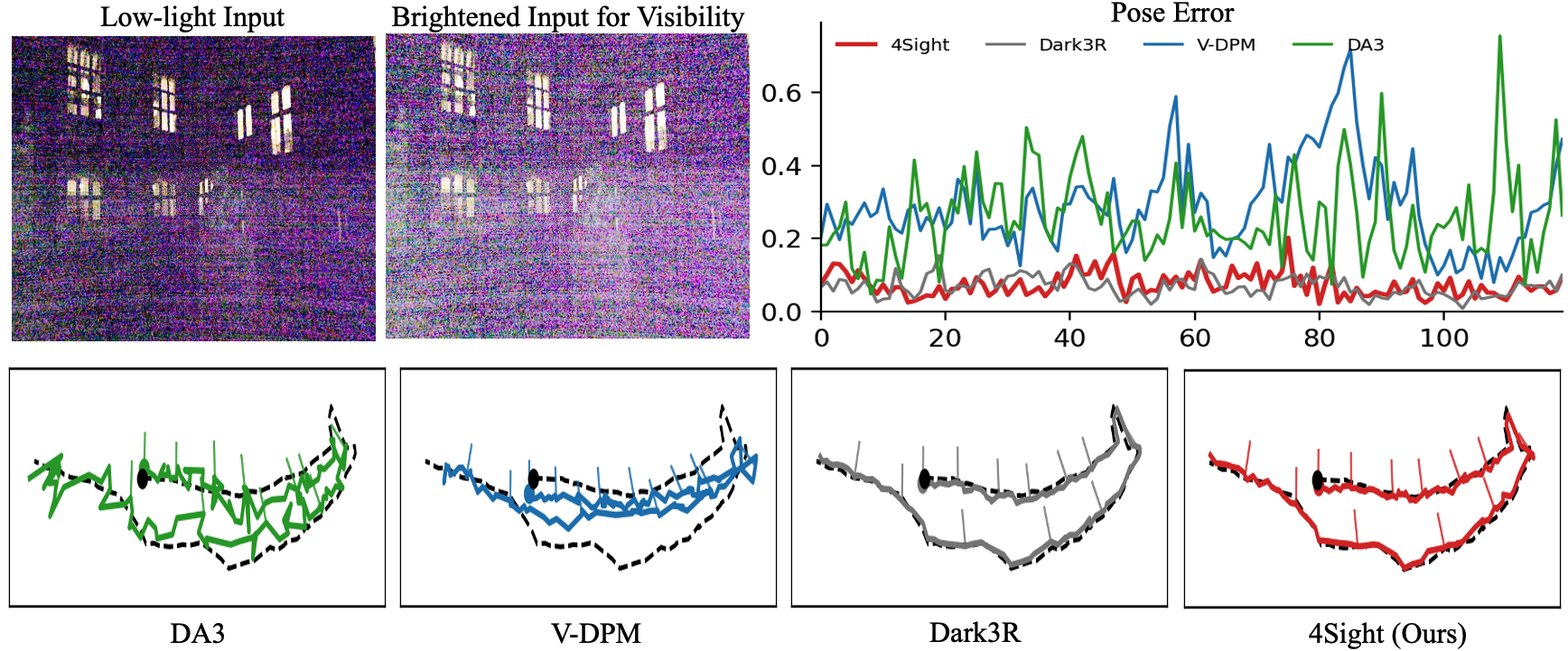}
        \vspace{-2mm}
    \caption{Camera pose estimation on the Dark3R sequence (first 120 frames). Top right: Per-frame camera position error (lower is better). Bottom: Top-down camera trajectories, with the black dashed line indicating the long-exposure reference.}
    \vspace{-1mm}
    \label{fig:dark3r_pose}

\end{figure*}

\begin{figure*}[t]
    \centering
    \vspace{-1mm}
    \includegraphics[width=\textwidth, trim=0 2cm 0 0, clip]{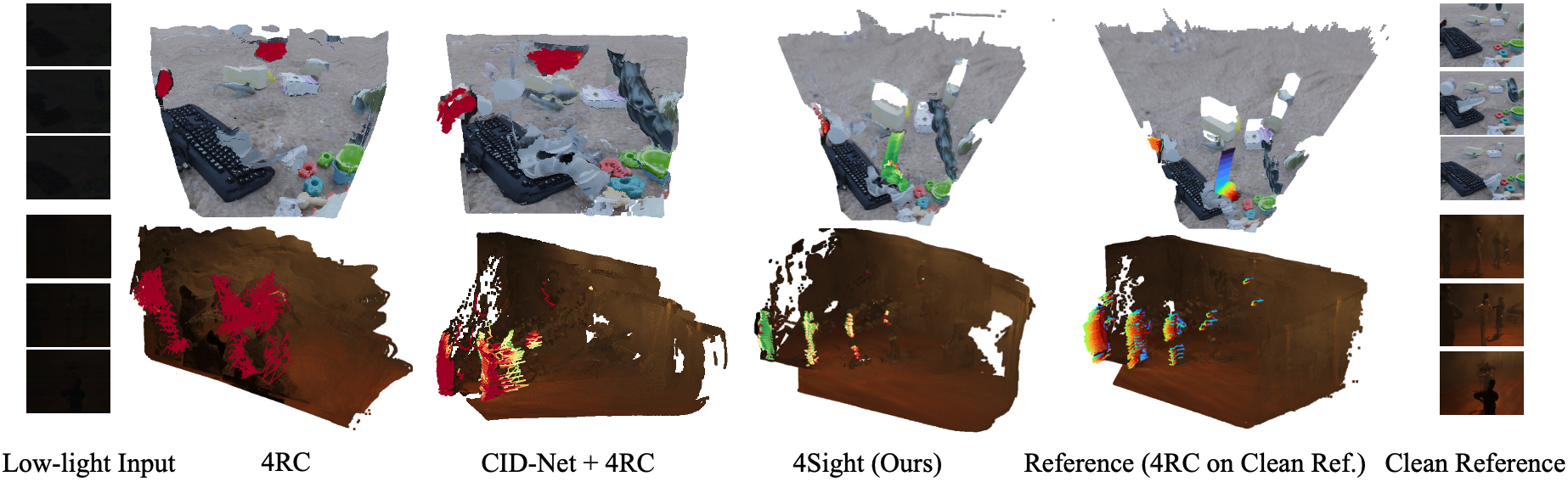}
    \includegraphics[width=\textwidth]{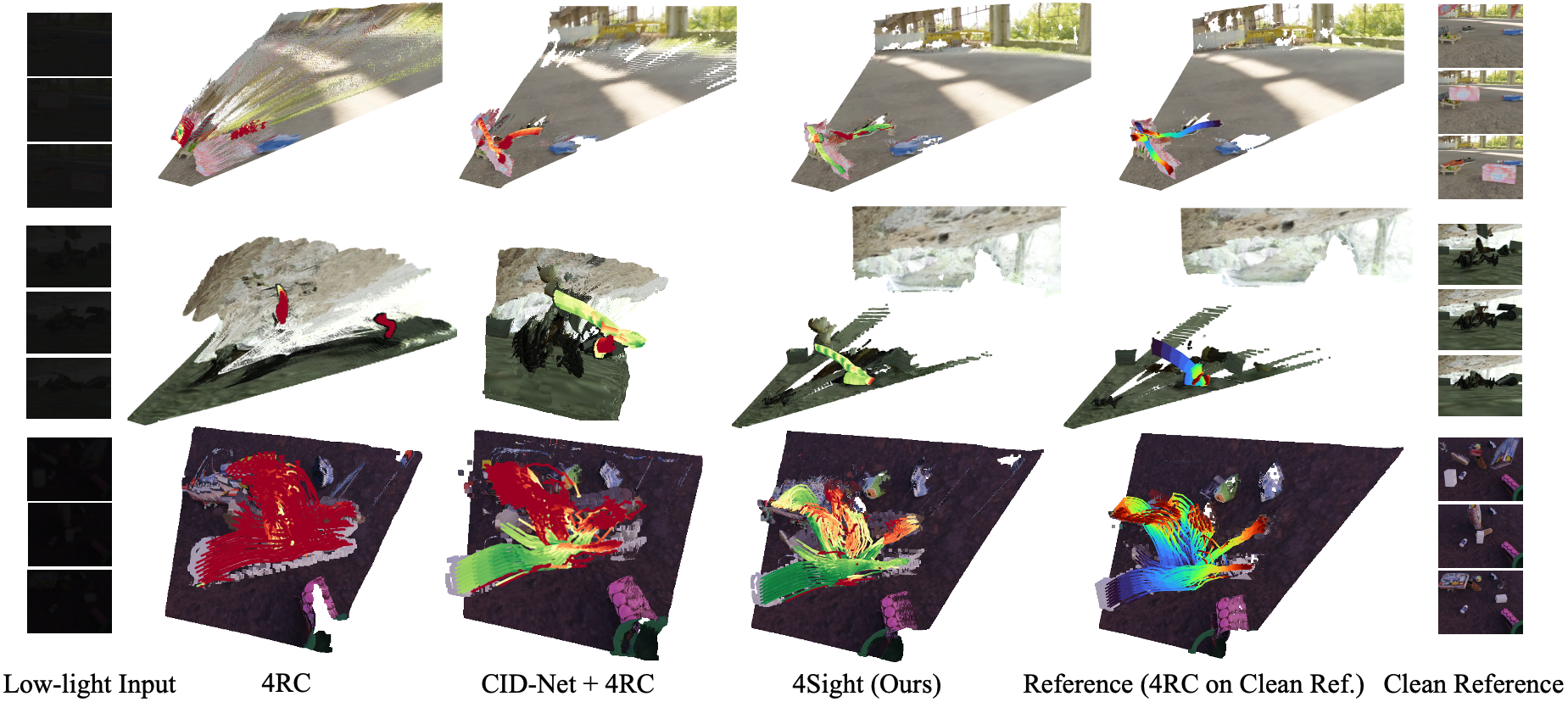}
    \caption{Qualitative 4D reconstruction and tracking under synthetic low-light degradation. The second row highlights long-range tracking performance.
    In this figure only, predicted trajectories are colored by per-frame 3D error relative to the reference (green: on track; red: error $\geq 0.15$), while reference trajectories (4RC on clean input) are colored by time.}
    \label{fig:syn_track}

\end{figure*}

\vspace{2mm}
\noindent\textbf{Camera Pose Estimation.}
We compare camera trajectories on the Dark3R statue sequence (\cref{fig:dark3r_pose}). Each prediction is Sim(3)-aligned to the reference trajectory obtained from the long-exposure capture. Under severe low-light noise, DA3 and V-DPM exhibit noticeable deviations from the reference trajectory, accompanied by larger fluctuations in frame-wise position errors. In contrast, 4Sight better preserves the overall trajectory shape and maintains relatively stable position errors throughout the sequence. Although Dark3R is trained on the benchmark's training split, 4Sight has not seen Dark3R-specific noise during training and achieves comparable trajectory accuracy. These results further support the generalization of 4Sight under unseen real-world noise without benchmark-specific adaptation.

\begin{figure*}[t]
    \centering
    \includegraphics[width=\textwidth]{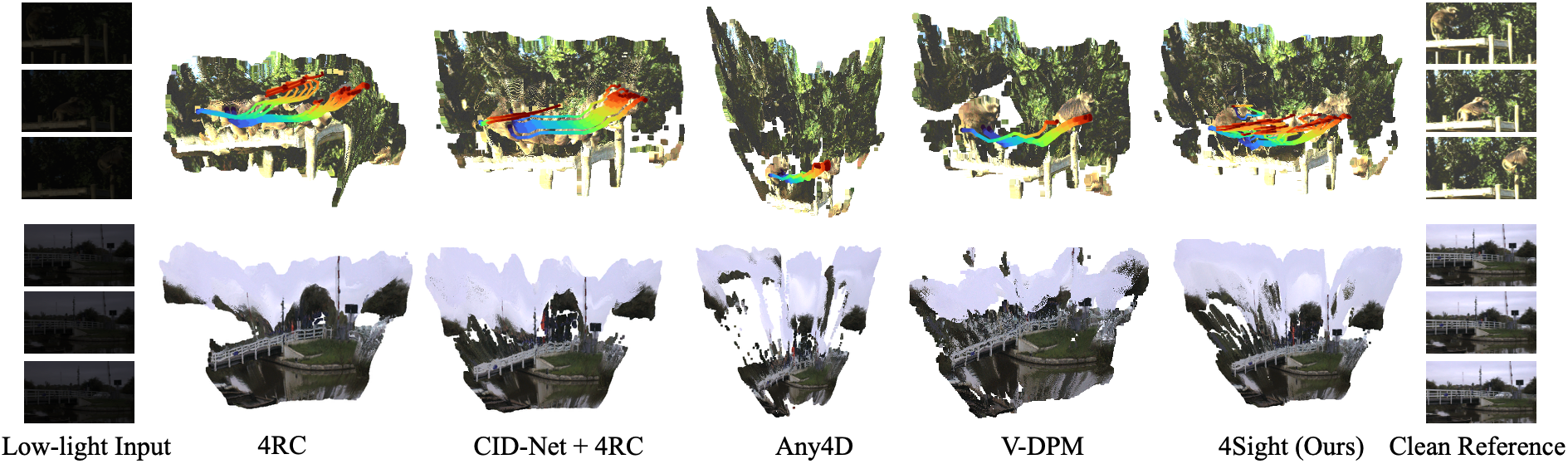}
    \caption{Qualitative 4D reconstruction and tracking failure cases on the outdoor OLiVES benchmark~\cite{olives2026}, involving fast motion, blur, and severe occlusion.}
    \label{fig:failcase}
\end{figure*}

\begin{figure*}[t]
    \centering
    \includegraphics[width=\textwidth]{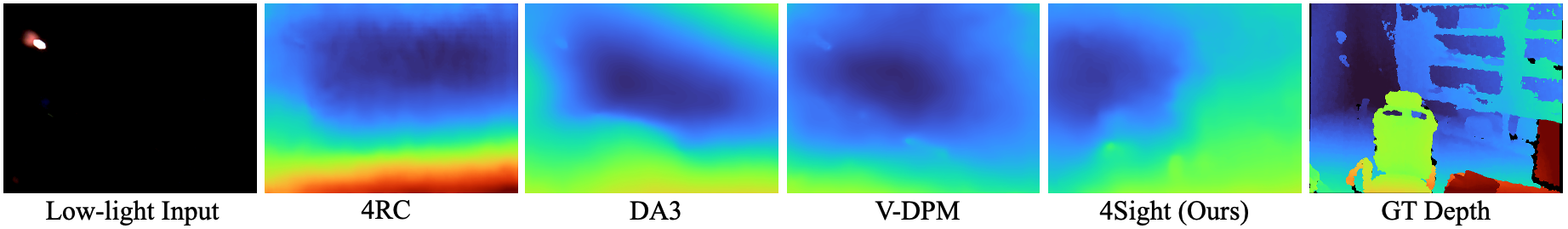}
    \caption{Failure case on the extremely dark ViViD++ sequence. }
    \label{fig:fail_vivid}
        \vspace{-2mm}
\end{figure*}

\subsection{Synthetic Low-light Reconstruction}
As shown in \cref{fig:syn_track}, 4Sight produces more coherent 3D geometry and trajectories under synthetic low-light degradation, closer to the clean-input reference than competing methods. While CID-Net improves the visibility of degraded inputs, the subsequent reconstruction still exhibits geometric distortions and inaccurate motion trajectories in several sequences. In contrast, 4Sight better preserves scene structure and the spatial organization of trajectories across different dynamic scenes. The second row further highlights its improved long-range tracking performance, with predicted trajectories more closely resembling those obtained from the clean input.

\begin{figure}[!t]
    \centering
    \includegraphics[width=0.49\linewidth]{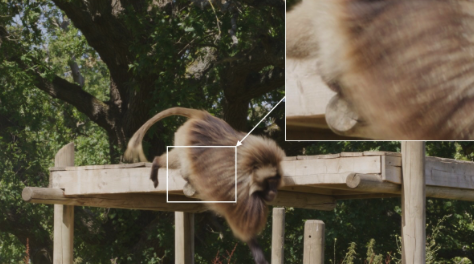}
    \hfill
    \includegraphics[width=0.49\linewidth]{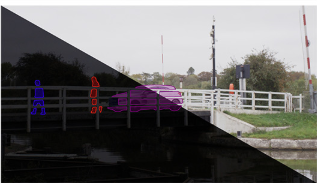}
    \caption{Close-ups of challenging OLiVES scenes. Left: A rapidly moving gelada exhibiting motion blur. Right: Distant pedestrians and a car partially occluded by railings, with colored masks for visualization.}
    \label{fig:olives_fail}
    \vspace{-4mm}
\end{figure}

\subsection{Failure Cases and Limitations}
On the outdoor LLVE OLiVES benchmark~\cite{olives2026}, challenging motion (\cref{fig:failcase} top) and occlusion (\cref{fig:failcase} bottom) can still lead to tracking failures. As illustrated in \cref{fig:olives_fail}, rapid animal motion introduces substantial motion blur, while small objects such as people and cars are heavily occluded by railings, limiting the visual information available for reliable reconstruction and tracking. Although 4Sight improves robustness to low-light degradation, maintaining reliable temporal correspondences remains challenging when object appearance changes rapidly or is only partially observable. 

As shown in \cref{fig:fail_vivid}, extremely dark ViViD++ sequences remain challenging for all evaluated methods, including 4Sight. With most scene details obscured by severe underexposure, the predicted depth maps capture only coarse spatial variations and lack accurate object boundaries and geometric structure. Unlike noise-dominated scenarios, where useful scene information may still be recoverable, extreme underexposure can result in substantial loss of visual information. This highlights an inherent limitation of RGB-only reconstruction under extreme low-light conditions.

\clearpage
{
    \small
    \bibliographystyle{ieeenat_fullname}
    \bibliography{main}
}